\documentclass[conference]{IEEEtran}
\IEEEoverridecommandlockouts
\usepackage{cite}
\usepackage{amsmath,amssymb,amsfonts}
\usepackage{graphicx}
\usepackage{textcomp}
\usepackage[table]{xcolor}
\usepackage{booktabs}
\usepackage[hidelinks]{hyperref}
\usepackage{eso-pic}

\begin{document}
\AddToShipoutPictureBG*{\AtPageLowerLeft{\put(\LenToUnit{0.6in},\LenToUnit{0.35in}){\parbox{\dimexpr\paperwidth-1.2in}{\scriptsize \copyright~2027 IEEE. Personal use of this material is permitted. Permission from IEEE must be obtained for all other uses, in any current or future media, including reprinting/republishing this material for advertising or promotional purposes, creating new collective works, for resale or redistribution to servers or lists, or reuse of any copyrighted component of this work in other works.}}}}
\bstctlcite{IEEEexample:BSTcontrol}

\title{ECSD: Edge-Constrained Shape Diffusion for\\Cross-Domain Plant Disease Diagnosis}

\author{\IEEEauthorblockN{Li-Yang Hsiao, Yuji Arima, and Hitoshi Iyatomi}
\IEEEauthorblockA{Hosei University, Tokyo, Japan\\
liyang.hsiao.6q@stu.hosei.ac.jp, yuji.arima.3m@stu.hosei.ac.jp, iyatomi@hosei.ac.jp}}

\maketitle

\begin{abstract}
Plant disease classifiers often perform poorly in unseen fields because training data do not adequately capture the diversity encountered in unseen fields,
and leaf morphology is one aspect of this diversity. We introduce
Edge-Constrained Shape Diffusion (ECSD), a synthetic data augmentation method
that increases leaf-shape diversity by deforming leaf edge maps using a
thin-plate spline transformation and guiding image generation with
ControlNet. Since ECSD only adds synthetic images to the
training set, the classifier and its inference cost on mobile devices remain
unchanged. On a six-class cross-domain eggplant disease dataset,
adding ECSD images of Bacterial Wilt, a class with low baseline recall,
improved the macro-F1 of ResNet18 from 73.0\% to 75.2\% and that of
ConvNeXt-Base from 76.3\% to 80.6\%, outperforming conventional diffusion
augmentation. For Bacterial Wilt itself, ECSD improved the F1-score of
ConvNeXt-Base from 64.5\% to 74.9\%. These results show that
shape-controlled synthetic data can improve cross-domain plant disease
classification.
\end{abstract}


\section{Introduction}

Plant diseases can cause serious crop yield loss and pose a major threat to
stable crop production \cite{fao}. Therefore, automatic plant disease
diagnosis is important for real agricultural applications, and image-based
diagnosis systems using mobile devices have been actively studied
\cite{upadhyay2025,mohanty2016}. Such systems allow farmers to diagnose diseases by photographing leaves with consumer devices, where the classifier must be robust to images taken in unseen fields. Deep learning has achieved good results in
plant disease classification, especially on controlled datasets
\cite{mohanty2016}. However, high accuracy on a controlled dataset does not
always mean that a model will perform well in real field environments. For
example, an offline mobile model for cassava disease diagnosis showed a 32\%
decrease in F1-score on real-world images with pronounced symptoms compared
with its test set
\cite{ramcharan2019}. In addition, even with more than 220,000 high-quality
images collected from actual fields, cross-domain diagnostic performance
remained limited \cite{shibuya2022}.

In real field environments, images are affected by lighting, background, and
other capture conditions \cite{barbedo2018}, as well as by differences in
developing conditions and environments across fields \cite{shibuya2022}. These differences create covariate shifts
between the training and test domains and may alter not only color and
texture but also the apparent size, position, and shape of leaves. The
limited diversity of training data relative to task complexity is a major
cause of the performance decrease in unseen domains \cite{wayama2024investigation,nogami2025}.
However, covering all capture conditions and symptom variations with real
images would require an impractically large number of samples
\cite{barbedo2018}. In particular, even when a disease class contains many
samples, the dataset may cover only a narrow range of leaf postures,
contours, and overall shapes. Morphological diversity is especially important for diseases that
cause leaf curling or wilting.
Therefore, a data augmentation method that increases morphology-level
diversity without additional field data collection is needed.

Standard data augmentation \cite{cubuk2019} can improve generalization, but it
mainly preserves the geometry already present in the source images and cannot
explicitly introduce new non-rigid leaf shapes. Generative data
augmentation can increase visual diversity. LeafGAN \cite{cap2022} and PPIG
\cite{kanno2021} have demonstrated that synthesizing diverse diseased images
improves diagnostic performance on test data from unseen environments. Diffusion models have
been shown to achieve better FID and KID scores than GANs on plant
disease images
\cite{muhammad2023}, and DA-Fusion \cite{trabucco2024} uses a pretrained
text-to-image diffusion model to vary the appearance of training images.
However, these appearance-oriented generative methods mainly increase the
diversity of color, texture, and lesion patterns, while the leaf shape is
either inherited from the source image or varies without explicit control.

ControlNet \cite{zhang2023} enables structural control of text-to-image
diffusion models using spatial conditions such as edge maps. HindwingLib
\cite{yang2025} further demonstrated that Canny edge maps can be deformed
using a thin-plate spline (TPS) \cite{bookstein1989} and used as ControlNet
conditions to generate leaf beetle hindwing images. Although TPS-based edge deformation has been explored for insect-wing synthesis, its effectiveness in improving cross-domain plant disease classification through morphology-aware augmentation remains largely unexplored.

To address these limitations, we introduce Edge-Constrained Shape Diffusion
(ECSD), a morphology-aware synthetic data augmentation method for plant disease
diagnosis. ECSD deforms structural edge conditions using TPS before
ControlNet-guided image generation, thereby introducing non-rigid leaf-shape
variation while maintaining a realistic disease appearance. By explicitly controlling morphology within the diffusion-based generation process, ECSD complements appearance-oriented augmentation methods. The main contribution of this study
is to establish morphology-controlled diffusion augmentation as an effective
approach to improving cross-domain plant disease classification. Through
controlled comparisons, we demonstrate that introducing non-rigid leaf-shape
variations provides benefits beyond conventional diffusion-based
augmentation. We evaluate ECSD
on cross-domain eggplant disease diagnosis, focusing on Bacterial Wilt and
Gray Mold. Since ECSD only adds synthetic images to the training set, the
classifier and its inference cost remain unchanged, which makes ECSD
applicable to lightweight models.

\begin{figure*}[t]
\centering
\includegraphics[width=\textwidth]{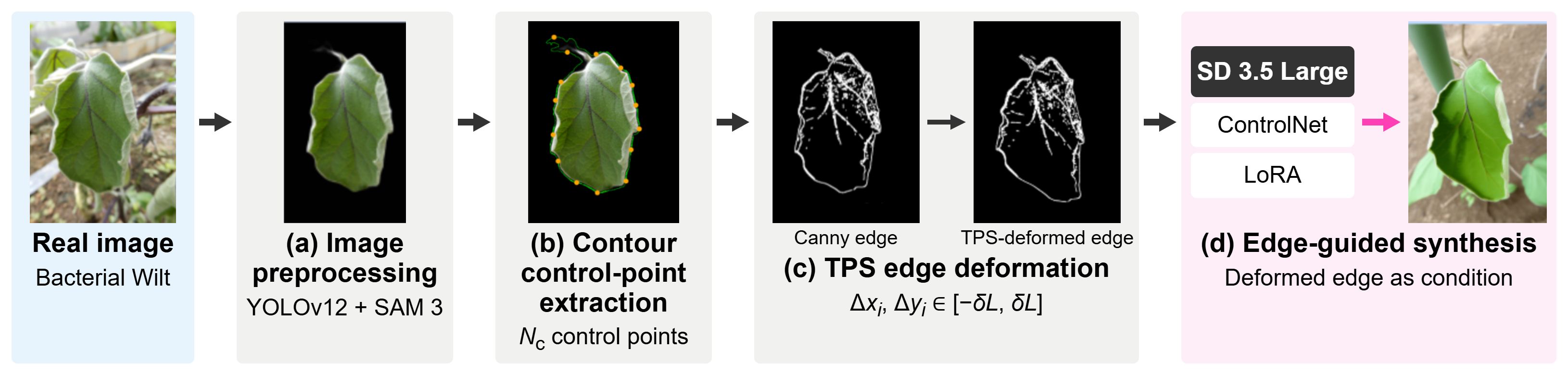}
\caption{Overview of ECSD. (a) Image preprocessing, (b) contour control-point extraction, (c) TPS-based edge deformation, and (d) edge-guided synthesis.}
\label{fig:overview}
\end{figure*}

\section{Edge-Constrained Shape Diffusion}

Fig.~\ref{fig:overview} shows an overview of ECSD. The core idea of ECSD is
to change the leaf shape by deforming the edge map with TPS before
ControlNet-guided generation. ECSD consists of four main stages: (a) image
preprocessing; (b) contour control-point extraction; (c) TPS-based edge
deformation; and (d) edge-guided synthesis. The generated images are then
added to the original training set for plant disease classification. Here,
the target class refers to the disease class for which synthetic images are
generated and added to the training set.

\subsection{Image Preprocessing}
A bounding-box detector and a foreground segmentation method are used to
extract the main leaf region from each training image of the target class.
In this study, YOLOv12 \cite{tian2025} is used for detection, and SAM~3
\cite{carion2025} is used for segmentation. The extracted leaf is maintained at its original resolution.

\subsection{Contour Control-Point Extraction}
The original SAM (ViT-H) \cite{kirillov2023} is used only to obtain the leaf
mask for contour control-point extraction. The largest external contour
of the mask is selected and stored as an ordered sequence of points. At most
$N_c = 16$ points are sampled at fixed index intervals as geometric control
points. Based on a preliminary visual comparison of different control-point
counts, 16 points produced the most stable deformations and most
consistently yielded plausible leaf shapes. These points do not represent
anatomical landmarks but provide a simple description of the outer leaf
boundary.

\subsection{TPS-Based Edge Deformation}
A Canny edge map is generated from the extracted leaf to preserve its
contour and visible internal structures while removing most color and
texture information. ECSD deforms this edge map using a thin-plate spline (TPS)
\cite{bookstein1989}. TPS is an interpolation method that maps a set of
source points exactly onto a set of target points while minimizing the
bending energy of the deformation. Therefore, moving only a small number of
contour points smoothly deforms the leaf boundary and its internal edges.

Let the contour control points be
\begin{equation}
  \mathcal{P}_c = \{\boldsymbol{p}_i\}_{i=1}^{N_c},
  \label{eq:points}
\end{equation}
where $\boldsymbol{p}_i = (x_i, y_i)$ is the coordinate of the $i$-th contour
point. A random displacement is added to each contour point to obtain its
target position:
\begin{equation}
  \boldsymbol{q}_i = \boldsymbol{p}_i + \Delta\boldsymbol{p}_i, \quad i = 1, \dots, N_c,
  \label{eq:offset}
\end{equation}
where $\Delta\boldsymbol{p}_i = (\Delta x_i, \Delta y_i)$ represents the
horizontal and vertical displacement. The offsets $\Delta x_i$ and $\Delta y_i$ are independently sampled from a uniform distribution over $(-\delta L, \delta L)$, where $L$ is the longer dimension of the source image and $\delta$ is the maximum per-axis displacement ratio relative to $L$. A larger $\delta$ produces stronger
shape deformation. The value of $\delta$ used in this study is described in
Section~\ref{sec:methods}.

The four image corners are also appended as fixed control points. The
contour control points are indexed from $1$ to $N_c$, whereas the four corner
points are indexed from $N_c + 1$ to $N_c + 4$. For the corner points, the
target positions are fixed such that $\boldsymbol{q}_i = \boldsymbol{p}_i$ for
$i = N_c + 1, \dots, N_c + 4$. The complete source and target control-point
sets are then defined as $\mathcal{P} = \{\boldsymbol{p}_i\}_{i=1}^{M}$ and
$\mathcal{Q} = \{\boldsymbol{q}_i\}_{i=1}^{M}$, respectively, where
$M = N_c + 4$.

\begin{figure*}[t]
\centering
\includegraphics[width=\textwidth]{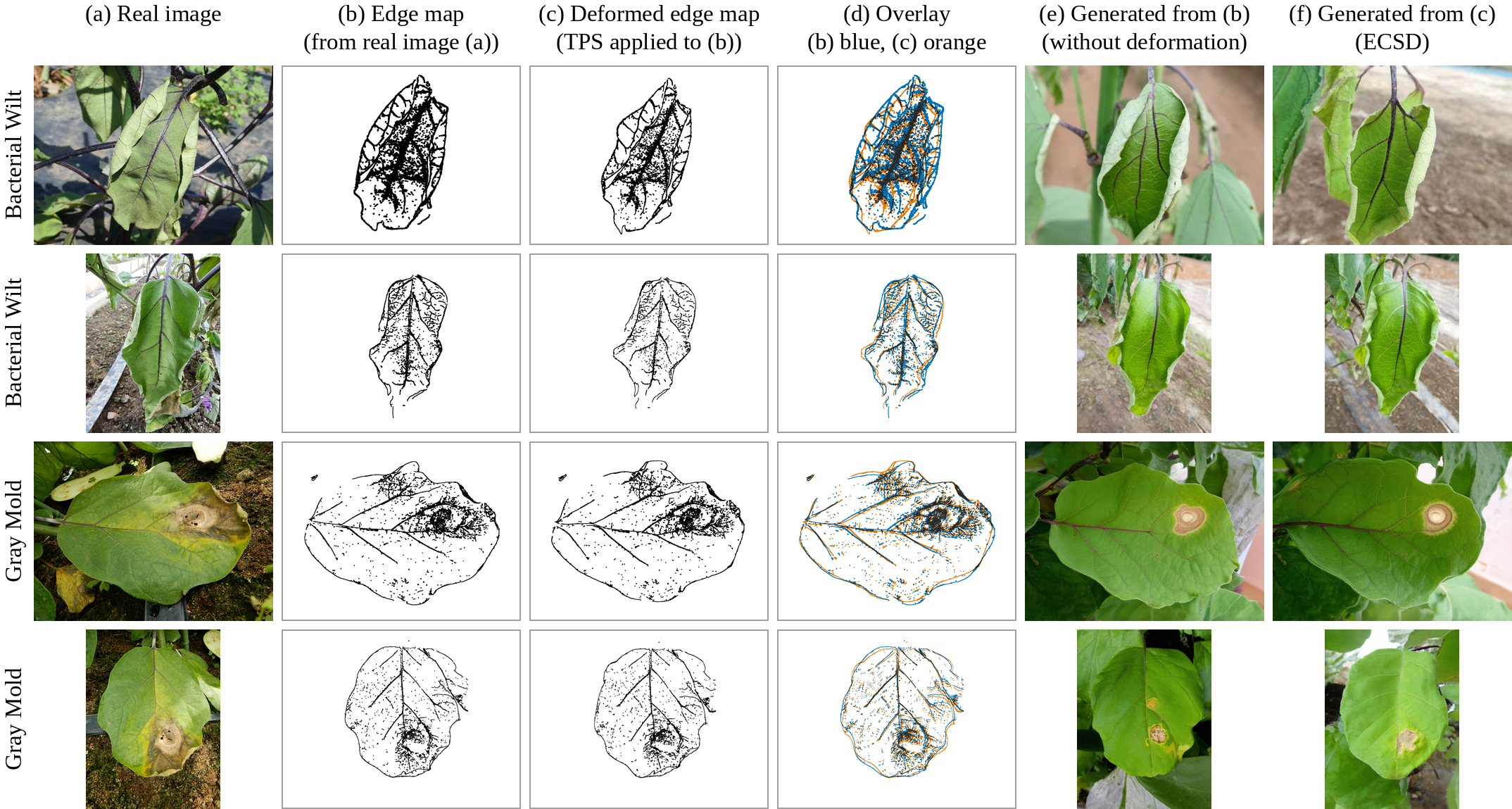}
\caption{Examples of TPS-based edge deformation and generated images for
Bacterial Wilt (top two rows) and Gray Mold (bottom two rows). (e) corresponds to
LDM + ControlNet, and (f) corresponds to ECSD.}
\label{fig:tps}
\end{figure*}

The source and target point pairs define a TPS
transformation $T$ satisfying
\begin{equation}
  T(\boldsymbol{p}_i) = \boldsymbol{q}_i, \quad i = 1, \dots, M.
  \label{eq:interp}
\end{equation}
The TPS transformation is expressed as
\begin{equation}
  T(\boldsymbol{x}) = \mathbf{A}\boldsymbol{x} + \boldsymbol{b}
  + \sum_{i=1}^{M} \boldsymbol{w}_i \, U\!\left(\lVert \boldsymbol{x} - \boldsymbol{p}_i \rVert_2\right),
  \label{eq:tps}
\end{equation}
where $\mathbf{A}\boldsymbol{x} + \boldsymbol{b}$ represents the global affine
component, and $\boldsymbol{w}_i$ is the non-rigid deformation weight associated
with the $i$-th control point. The radial basis function is defined as
\begin{equation}
  U(r) = r^2 \log (r^2), \quad U(0) = 0.
  \label{eq:rbf}
\end{equation}
The parameters $\mathbf{A}$, $\boldsymbol{b}$, and $\boldsymbol{w}_i$ are obtained by
solving the standard TPS interpolation system using the source and target
control-point pairs. The resulting transformation is applied to the entire
Canny edge map, so that both the outer contour and internal edge structures
are smoothly deformed. Examples of edge maps before and after TPS-based deformation
and the corresponding generated images are shown in Fig.~\ref{fig:tps}.

\subsection{Edge-Guided Synthesis}
The deformed edge map is used as the condition image for ControlNet
\cite{zhang2023}. A latent diffusion model (LDM) \cite{rombach2022} receives this condition image and a text prompt
describing the target disease. ControlNet guides the output to follow the
modified leaf structure, while the LDM generates leaf color, disease spots,
texture, lighting, and other visual details.

ECSD can be used with any LDM
that accepts a ControlNet condition. In this study, Stable Diffusion~3.5
Large \cite{sd35large}, which generates images in a latent space with a
rectified flow transformer \cite{esser2024}, is used as the LDM together with
its official Canny ControlNet \cite{sd35controlnet}. The conditioning scale
is set to 1.0, and the condition is applied only during the first 35\% of the
denoising steps, so that ControlNet guides the overall leaf structure while
the LDM generates the visual details. A low-rank adaptation (LoRA) adapter
\cite{hu2022}, trained only on real images of the target class from the
training set, is applied in all generation-based settings. The text prompt
is ``\{disease name\} leaf, realistic, highly detailed, macro photography,
natural, leaf,'' and the negative prompt is ``blurry, low quality, low
resolution, ugly, duplicate, watermark, text, logo, signature.'' Images are
generated with 70 sampling steps and a guidance scale of 5.5, with the longer
side resized to 768 pixels.

This design separates shape control from appearance generation. TPS changes
the structural condition before generation, and the LDM generates the final
image. Different offsets can produce different edge structures, while the
diffusion process adds visual variation.

The resulting ECSD images are added to the original training set as
additional samples rather than used to replace real images. Image generation
is performed once, offline, before classifier training. Therefore, the
architecture and inference cost of the classifier remain unchanged, and ECSD
adds no computational cost when the model is deployed on a mobile device.

\section{Experiments}

\subsection{Dataset and Target Class Selection}
This study uses a six-class eggplant disease classification task under a
cross-domain setting. The training set contains 33,504 real images, and the
test set contains 3,538 images. The six classes are Healthy, Powdery Mildew,
Gray Mold, Leaf Mold, Leaf Spot, and Bacterial Wilt. The images were
collected in real fields (farms), and in this study each field is regarded
as a domain. The training and test sets consist of images from different
fields, so the test set measures generalization to unseen fields. The
numbers of training and test images for each class are listed in
Table~\ref{tab:data}; the class distribution differs between the two sets.

\begin{table}[t]
\centering
\caption{Numbers of real training and test images for each class. Synthetic images are not included; in each synthetic-data setting, 2,500 generated images of the target class are added to the training set only.}
\label{tab:data}
\begin{tabular}{lrr}
\toprule
Class & Train & Test \\
\midrule
Healthy & 12,431 & 1,122 \\
Powdery Mildew & 7,936 & 938 \\
Gray Mold & 1,024 & 166 \\
Leaf Mold & 3,188 & 732 \\
Leaf Spot & 5,510 & 118 \\
Bacterial Wilt & 3,415 & 462 \\
\midrule
Total & 33,504 & 3,538 \\
\bottomrule
\end{tabular}
\end{table}

Synthetic data generation mainly focuses on Bacterial Wilt because it shows
particularly poor classification performance, especially low recall, in the
baseline. In addition, its curling- and wilting-related symptoms involve
changes in leaf posture and overall geometry rather than only surface-level
spots or discoloration. Therefore, Bacterial Wilt provides a suitable target
for evaluating morphology-aware synthetic data generation. Note that experts
diagnose Bacterial Wilt by observing the whole plant rather than leaf
symptoms alone; in this dataset, Bacterial Wilt images show single leaves
and, as with the other classes, are classified from a single image. Gray
Mold is used as an additional target. It has the fewest training samples, and its
symptoms appear mainly as surface lesions; therefore, it is used to examine
whether ECSD is also effective for a disease whose symptoms are less related
to leaf shape.

\subsection{Methods Compared and Additional Analyses}
\label{sec:methods}
We compare five training configurations across the experiments. For each synthetic-data setting, 2,500
generated images of the target class are added to the original training set
rather than used to replace real images. The same LDM, LoRA adapter, prompt,
and sampling settings described in Section~II are used for all
generation-based settings. For ECSD, $\delta$ is set to 2.5\% of the longer
side of the image (50 pixels for the source images, whose longer side is
2,000 pixels).
\begin{itemize}
  \item \textit{Baseline}: The classifier is trained using only real images.
  \item \textit{LDM}: Images for generative data augmentation are generated
        using only the LDM, without ControlNet or other external
        conditioning methods.
  \item \textit{LDM + ControlNet}: Images are generated using the LDM with
        ControlNet conditioned on the original leaf edge map (i.e., ECSD
        without TPS deformation, $\delta = 0$).
  \item \textit{ECSD}: ControlNet is conditioned on a TPS-deformed leaf edge
        map to introduce non-rigid shape variation.
  \item \textit{ECSD (GM + BW)}: ECSD images are generated for both Gray Mold
        and Bacterial Wilt (2,500 images each).
\end{itemize}
The comparison between LDM + ControlNet and ECSD isolates the effect of
TPS-based deformation, because both settings use the same ControlNet-guided
generation process and differ only in whether the edge condition is
deformed.

In addition, the number of generated Bacterial Wilt images added to the
training set is varied from 500 to 3,500 in steps of 500 to examine how the amount of
synthetic data affects classification performance. ECSD and LDM are
compared using both classifiers described in Section~\ref{sec:classifier}.
This experiment examines whether the difference between ECSD and
LDM holds across different amounts of synthetic data rather than only at a
single setting.

Finally, $\delta$ is set to 0\%, 1.0\%, 2.5\%, and 3.5\% of the longer side (0,
20, 50, and 70 pixels) to examine how the strength of TPS-based deformation
affects classification performance. $\delta = 0$ applies no deformation and
is therefore identical to LDM + ControlNet. For each value of $\delta$, 2,500 generated Bacterial Wilt images are added to the training set,
and ConvNeXt-Base is used as the classifier.

\subsection{Classifiers and Evaluation Metrics}
\label{sec:classifier}
ResNet18~\cite{he2016} (11.7M parameters), the smallest configuration of the ResNet family, and
ConvNeXt-Base~\cite{liu2022} (89M parameters), both initialized with weights pretrained on ImageNet-1K, are
used as classifiers to examine whether the effect of ECSD depends on the
classifier. Their final fully connected layers are replaced with a
six-class output layer, and all model parameters are fine-tuned on the
training data. Input images are resized to $224 \times 224$ and normalized
with the ImageNet mean and standard deviation. AdamW with a weight decay of
$5 \times 10^{-4}$ is used, with a learning rate of $5 \times 10^{-4}$, a
cosine schedule, a batch size of 32, and 10 epochs. Only random horizontal
flipping is used as standard data augmentation, so that the effect of the
generated images can be observed clearly. All settings use the same original training data and test set, image size, optimizer, learning rate, batch size,
epochs, and data augmentation; only the added synthetic data differ.

Classification performance is evaluated using accuracy, macro-precision,
macro-recall, and macro-F1 over the six classes, and the precision, recall,
and F1-score of the target classes. Macro-F1 is used as the main metric.

\section{Results}

\begin{table}[t]
\centering
\caption{Classification results on the cross-domain test set with Bacterial
Wilt as the target class. All values are percentages. Under Overall, P, R, and F1 are macro-averaged over the six classes, whereas Acc denotes overall accuracy. Under Bacterial Wilt, P, R, and F1 are class-specific metrics. All
synthetic-data settings use 2,500 generated Bacterial Wilt images.}
\label{tab:bw}
\setlength{\tabcolsep}{3.5pt}
\begin{tabular}{lccccccc}
\toprule
 & \multicolumn{4}{c}{Overall} & \multicolumn{3}{c}{Bacterial Wilt} \\
\cmidrule(lr){2-5}\cmidrule(lr){6-8}
Method & P & R & F1 & Acc & P & R & F1 \\
\midrule
\rowcolor{gray!15}\multicolumn{8}{l}{\textit{ResNet18}} \\
Baseline & 79.3 & 73.0 & 73.0 & 79.7 & 86.9 & 45.9 & 60.1 \\
LDM & 79.1 & 73.2 & 73.2 & 79.8 & \textbf{88.5} & \textbf{51.7} & \textbf{65.3} \\
LDM + ControlNet & 79.8 & \textbf{73.8} & 74.4 & 80.2 & 86.3 & 47.6 & 61.4 \\
ECSD (ours) & \textbf{81.0} & 73.6 & \textbf{75.2} & \textbf{80.4} & 85.3 & 47.8 & 61.3 \\
\rowcolor{gray!15}\multicolumn{8}{l}{\textit{ConvNeXt-Base}} \\
Baseline & 82.3 & 75.9 & 76.3 & 81.7 & \textbf{95.3} & 48.7 & 64.5 \\
LDM & 84.4 & 77.2 & 78.5 & \textbf{84.4} & 89.8 & 59.3 & 71.4 \\
LDM + ControlNet & 82.8 & 76.3 & 76.9 & 83.6 & 89.8 & 60.8 & 72.5 \\
ECSD (ours) & \textbf{84.7} & \textbf{79.5} & \textbf{80.6} & 84.2 & 88.5 & \textbf{64.9} & \textbf{74.9} \\
\bottomrule
\end{tabular}
\end{table}

\begin{table}[t]
\centering
\caption{Classification results on the cross-domain test set with Gray Mold
(GM) as a target class. All values are percentages. ECSD (GM + BW) adds 2,500 ECSD images for each of GM
and Bacterial Wilt (BW).}
\label{tab:gm}
\setlength{\tabcolsep}{4pt}
\begin{tabular}{lcccc}
\toprule
Method & Macro-F1 & Accuracy & GM F1 & BW F1 \\
\midrule
\rowcolor{gray!15}\multicolumn{5}{l}{\textit{ResNet18}} \\
Baseline & 73.0 & 79.7 & 53.9 & 60.1 \\
LDM (GM) & 74.4 & 79.2 & 58.4 & 61.9 \\
ECSD (GM) & \textbf{75.9} & 80.2 & \textbf{64.6} & 61.5 \\
ECSD (GM + BW) & 74.4 & \textbf{80.5} & 56.0 & \textbf{66.0} \\
\rowcolor{gray!15}\multicolumn{5}{l}{\textit{ConvNeXt-Base}} \\
Baseline & 76.3 & 81.7 & 65.9 & 64.5 \\
LDM (GM) & 76.1 & 81.7 & 60.4 & \textbf{68.4} \\
ECSD (GM) & 78.1 & 83.0 & 64.6 & 68.3 \\
ECSD (GM + BW) & \textbf{79.1} & \textbf{83.9} & \textbf{69.3} & 67.5 \\
\bottomrule
\end{tabular}
\end{table}

\subsection{Comparison with Other Methods}
Table~\ref{tab:bw} shows the results with Bacterial Wilt as the target class.
With both classifiers, ECSD achieved a higher macro-F1 than the baseline and
LDM. For Bacterial Wilt, ECSD improved the F1-score of ConvNeXt-Base mainly
by increasing recall, whereas with ResNet18 its Bacterial Wilt F1-score was
lower than that of LDM.

Table~\ref{tab:gm} shows the results when Gray Mold is used as a target
class, either alone (GM) or together with Bacterial Wilt (GM + BW). With
ResNet18, ECSD achieved the highest macro-F1 and Gray Mold F1-score. With
ConvNeXt-Base, ECSD achieved a higher macro-F1 than the baseline and LDM,
but its Gray Mold F1-score was slightly lower than that of the baseline,
although higher than that of LDM. Adding generated images for
both classes did not always give additive gains: with ResNet18, ECSD (GM + BW)
achieved a lower macro-F1 than ECSD with either target alone, whereas with
ConvNeXt-Base it achieved the highest macro-F1 and Gray Mold F1-score. Note
that ECSD (GM + BW) uses twice as many synthetic images as the single-target
settings; therefore, this comparison does not isolate the effect of
multi-class augmentation from that of augmentation size.

\subsection{Effect of Edge Deformation}
With ConvNeXt-Base, LDM achieved a higher macro-F1 than LDM + ControlNet,
whereas LDM + ControlNet performed slightly better on Bacterial Wilt. ECSD
outperformed LDM + ControlNet in both macro-F1 and Bacterial Wilt F1-score.
With ResNet18, LDM + ControlNet outperformed LDM in macro-F1, and ECSD further
improved it, whereas the Bacterial Wilt F1-scores of LDM + ControlNet and
ECSD were almost the same.
When $\delta$ was set to 0\%, 1.0\%, 2.5\%, and 3.5\%, the macro-F1 was
76.9\%, 78.6\%, 80.6\%, and 80.0\%, respectively. All settings with
deformation outperformed the setting without deformation, and the results
for 2.5\% and 3.5\% were similar.

\subsection{Number of Generated Images}
When the number of generated Bacterial Wilt images was varied from 500 to
3,500, ECSD achieved a higher macro-F1 than the baseline at all augmentation sizes with
both classifiers. With ConvNeXt-Base, ECSD outperformed LDM at six of the
seven augmentation sizes (average macro-F1 79.1\% vs.\ 77.5\%), whereas LDM was below
the baseline with 500 images (75.6\% vs.\ 76.3\%). With ResNet18, ECSD
outperformed LDM from 2,000 images onward, but LDM was equal or slightly
higher with 500--1,500 images (average 75.3\% vs.\ 74.6\%). The number of
images that gave the highest macro-F1 differed between the classifiers
(2,000 for ResNet18 and 1,000 for ConvNeXt-Base), and performance did not
increase monotonically with the number of images.

\section{Discussion}

\subsection{Effect of Shape Variation}
ECSD outperformed LDM in macro-F1 in all four comparisons
(both classifiers with each target). Because LDM uses the same LoRA adapter and prompt but no shape
control, this result suggests that controlled leaf shape variation provides
training samples that appearance-oriented generation alone does not. With
ConvNeXt-Base, LDM achieved a higher macro-F1 than LDM + ControlNet, while
LDM + ControlNet performed slightly better on Bacterial Wilt. This suggests that conditioning
on the original edge map may preserve structural information useful for the
target class, but does not necessarily improve overall classification
performance. The improvement in macro-F1 obtained by ECSD over LDM + ControlNet with both
classifiers suggests
that non-rigid variation in the structural condition provides useful
morphological information beyond the original leaf geometry. As shown in
Fig.~\ref{fig:tps}, TPS-based deformation changes the leaf contour and its
internal edges, which ControlNet then transfers to the generated images. The
largest Bacterial Wilt gain was obtained with
ConvNeXt-Base, which is consistent with the shape-related symptoms of this
disease, such as curling and wilting.

\subsection{Dependence on the Classifier and Disease}
ECSD improved the macro-F1 of both classifiers, but its effect on Bacterial
Wilt depended on the classifier. ECSD improved the Bacterial Wilt F1-score of
ConvNeXt-Base from 64.5\% to 74.9\%, whereas that of ResNet18 remained almost
unchanged (60.1\% to 61.3\%). One possible reason is that the smaller model
has less capacity to learn the shape variation added by ECSD. Because image generation is
performed offline and the deployed classifier is unchanged, these gains come
with no additional inference cost on mobile devices.

The effect of ECSD also depended on the target disease. With ConvNeXt-Base,
ECSD improved Bacterial Wilt but not Gray Mold, whose symptoms appear mainly
as surface lesions rather than changes in leaf shape. In contrast, ResNet18
showed a large gain in Gray Mold. Because Gray Mold has the fewest training
images (1,024), additional samples may be particularly useful for the
smaller model, regardless of the type of variation they add.

\subsection{Limitations}
This study has several limitations. First, only two target classes were
examined. Second, the random control-point
displacements do not model real wilting or curling patterns and may
produce unrealistic shapes. Third, generation with a large diffusion model
is computationally expensive, although it is performed only once. Finally,
some test classes are small (166 Gray Mold and 118 Leaf Spot images), which
makes class-wise scores sensitive to a few predictions. Future work will
evaluate ECSD on more crops and diseases and explore biologically guided
deformation and quality filtering of generated images.

\section{Conclusion}
This study proposed ECSD, a morphology-aware synthetic data augmentation method for
plant disease classification. ECSD changes the edge structure of a leaf
before image generation and uses the deformed edge map to guide an LDM. This
process introduces new leaf-shape variation while maintaining a realistic
disease appearance. On a six-class cross-domain eggplant disease dataset,
ECSD outperformed the baseline and conventional diffusion augmentation with
both classifiers, improving the macro-F1 of ResNet18 from 73.0\% to 75.2\%
and that of ConvNeXt-Base from 76.3\% to 80.6\%. The comparison with
LDM + ControlNet and the analysis of deformation magnitude showed that this
improvement is related to edge deformation. These results suggest that ECSD
can improve the diagnosis of disease classes
whose morphological diversity is insufficient in a given dataset by
expanding their training data through shape-controlled generation. In
addition, because image generation is performed offline and the classifier
is unchanged, this improvement comes with no additional inference cost on
mobile devices.

\section*{Acknowledgment}
This work was supported in part by JSPS KAKENHI Grant Number JP 24K15706.

\bibliographystyle{IEEEtran}
\bibliography{refs}

\end{document}